\documentclass[11pt,a4paper]{article}

\usepackage[margin=0.72in]{geometry}
\usepackage{float}
\usepackage{caption}
\usepackage{mathptmx}
\usepackage{microtype}
\usepackage{graphicx}
\usepackage{amsmath,amssymb}
\usepackage{booktabs}
\usepackage{adjustbox}
\usepackage{array}
\usepackage{enumitem}
\usepackage{xcolor}
\usepackage{tikz}
\usepackage{float}
\usepackage{titlesec}
\usepackage{alltt}
\usepackage[framemethod=tikz]{mdframed}
\usepackage{tcolorbox}
\tcbuselibrary{breakable}
\usepackage{hyperref} 
\usepackage{listings}
\usepackage{float}
\usetikzlibrary{
    positioning,
    arrows.meta,
    shapes.geometric,
    fit,
    calc
}

\newmdenv[
  backgroundcolor=gray!8,
  linecolor=gray!30,
  linewidth=0.4pt,
  roundcorner=2mm,
  innerleftmargin=4mm, innerrightmargin=4mm,
  innertopmargin=3mm, innerbottommargin=3mm
]{codebox2}

\newtcolorbox{codebox}{
  colback=gray!8,
  colframe=gray!30,
  boxrule=0.4pt,
  arc=2mm,
  left=4mm, right=4mm, top=3mm, bottom=3mm,
  fontupper=\ttfamily\small,
  breakable
}

\hypersetup{
    colorlinks=true,
    linkcolor=black,
    citecolor=black,
    urlcolor=blue
}

\titleformat{\section}
  {\large\bfseries}
  {\thesection.}
  {0.5em}
  {}
\titlespacing*{\section}{0pt}{9pt}{4pt}
\titlespacing*{\subsection}{0pt}{6pt}{2pt}

\titleformat{\subsection}
  {\normalsize\bfseries}
  {\thesubsection}
  {0.5em}
  {}

\setlist{nosep,leftmargin=1.4em}

\definecolor{darkblue}{RGB}{25,55,90}
\definecolor{lightblue}{RGB}{235,242,249}
\definecolor{lightgray}{RGB}{245,245,245}
\definecolor{darkgray}{RGB}{70,70,70}

\newcommand{\tabsetup}{\small\setlength{\tabcolsep}{4pt}}
\newcommand{\best}[1]{\textbf{#1}}
\newcommand{\second}[1]{\underline{#1}}
\usepackage{fancyhdr}
\usepackage{afterpage}

\begin{document}

\renewcommand{\thefootnote}{}
\footnotetext{
$^{*}$ All authors contributed equally to this work.
\quad
\textbf{Corresponding author:}
\texttt{mohith.kotiya@research.iiit.ac.in}
}

\begin{center}

{\LARGE \bfseries
Typed Plans, Lightweight Judges: Rethinking Representation and Verification in Tool-Calling Agents
\par}

\vspace{0.2cm}

{\large LMA Final Report}

\vspace{0.4cm}

\begin{tabular}{c}
\textbf{
Akshat Pandey$^{1,*}$ \quad
Aryan Jain$^{1,*}$ \quad
Sarwari Mallela$^{1,*}$ \quad
Kotiya Mohith Goud$^{1,*}$
}\\[6pt]

$^{1}$ International Institute of Information Technology, Hyderabad, India

\end{tabular}

\end{center}

\begin{abstract}
Tool-calling agents let language models act through external APIs and are now used in many assistants and automation pipelines. Existing works improve
tool planning by adding a large reviewer model that checks every provisional
call, or by structuring the problem with graphs and search-based methods.
These approaches have two problems. They are costly, because they run a heavy model on every call, even for simple tasks that a small model could handle.
They are also not deterministic: an LLM reviewer can hallucinate, so it may approve a wrong plan or break a correct one, and the outcome cannot be predicted in advance. We propose a JEV-based architecture that adds certainty to planning at lower cost. A Qwen3-4B\cite{qwen38} planner writes a typed intermediate
representation (IR) with explicit data references, return types and a safe/danger tag; JEV, a decision-only verifier that returns label probabilities and is applied with a fixed threshold, screens the plan before execution and each step after it; and a 27B editor and judge run only when
JEV flags a problem. We compare with Reinforced Agent (GPT-4o with an o3-mini
reviewer) on BFCL. On BFCL Non-Live, our 4B planner matches the reviewer
system (91.2 vs.\ 91.8 relevance, and above the 90.9 of GPT-4o alone) while
using $9.5\times$ fewer reviewer calls, $19\times$ less harm (0.6\% vs.\
11.7\%) and a $2.9\times$ higher help\,:\,harm ratio ($9.1{:}1$ vs.\
$3.1{:}1$). LoRA tuning raises relevance to 94.9, and typed IR is broken less
by the reviewer than a graph plan (help\,:\,harm $9.1{:}1$ vs.\ $3.7{:}1$).
Similar performance is seen on TaskBench and $\tau^2$-bench. Typed plans with
selective, probabilistic verification thus match a large reviewer at a
fraction of the cost.
\end{abstract}
\section{Introduction}
\label{sec:intro}





Tool-calling agents are language models that plan and issue calls to external tools and APIs, and agentic systems built on them are increasingly how LLMs do real work: booking, searching, editing records and running workflows. They are needed because a model alone cannot reach live data or change the world, and because tool calls have side effects, a wrong plan costs more than a wrong sentence. The idea grew in steps. Chain-of-thought prompting \cite{chainofthoughtpromptingelicitsreasoning} showed that models reason better when they write out intermediate steps, ReAct \cite{yaoreact} interleaved that reasoning with actions and observations, and LLMCompiler \cite{kim2024llmcompilerparallelfunction} turned the steps into a dependency-aware plan that can run in parallel.

Recent methods add a second component that checks the plan. Reinforced Agent \cite{reinforcedagent} separates the tool-calling agent from a reviewer that checks every provisional call, and shows that reviewers both fix and introduce errors, with harm on up to 14.2\% of tasks. GNNVerifier \cite{gnnverifier} writes plans as attributed graphs and scores them with a graph neural network, and ToolTree \cite{tooltree} searches over tool trajectories with Monte Carlo tree search and pre- and post-execution evaluation. These methods have three issues. They are costly, because a heavy model reviews or searches on every call even for simple tasks a small model could solve. They are not deterministic, because an LLM reviewer can hallucinate and approve a wrong plan or break a correct one. And how a plan is written, and whether that makes it safer to check, is studied far less than the reviewer itself.

We therefore ask two research questions.
\begin{enumerate}
    \item Can a smaller LLM planner with a lightweight gate match large-reviewer systems?
    \item Does a typed intermediate representation (IR) is a better and more structured way of representing a problem to tool-calling agents? 
\end{enumerate}

\textbf{Contributions.}
\begin{enumerate}
    \item \textbf{A new plan representation.} A typed IR with explicit data references, return types and safe/danger tags, plus a rule-based text view, for structured tool-use planning.
    \item \textbf{An architecture.} A JEV-based architecture \cite{jev} that screens each plan before execution and each step after it, and calls a 27B editor or judge only when flagged, with wave-wise parallel execution and output caching.
    \item \textbf{A fine-tuning dataset.} A 19K-plan, LLM-judged IR dataset for LoRA-based planner fine-tuning.
\end{enumerate}

\section{Literature Review}
\label{sec:litreview}

\subsection{Tool-Calling Agents and Planning}

Tool-calling agents have evolved from generating intermediate reasoning steps to planning and executing sequences of external actions. Chain-of-Thought prompting improves reasoning by eliciting intermediate steps \cite{chainofthoughtpromptingelicitsreasoning}, while ReAct interleaves reasoning with tool calls and observations \cite{yaoreact}. LLMCompiler further introduces dependency-aware planning, allowing independent tool calls to execute in parallel \cite{kim2024llmcompilerparallelfunction}. However, generating a plan does not guarantee its correctness, making verification an important component of reliable tool execution.

\subsection{Structured Plan Verification}

GNNVerifier \cite{gnnverifier} represents plans as attributed directed graphs, with nodes corresponding to subtasks and edges capturing their dependencies. A graph neural network evaluates these structures to identify potentially problematic components and guide localized corrections. While this makes plan dependencies explicit, it primarily focuses on pre-execution verification.

This motivates exploring alternative structured representations. A typed intermediate representation (IR) can explicitly encode tool arguments, data dependencies, and return types, making inconsistencies between operations easier to identify. Unlike graph representations that primarily capture task relationships, typed IR additionally specifies the expected interfaces between operations.

\subsection{LLM-Based Reviewers and Execution Feedback}

Reinforced Agent \cite{reinforcedagent} introduces a separate LLM reviewer to evaluate provisional tool calls and provide corrective feedback. An important aspect of this work is its evaluation of both Helpfulness and Harmfulness, recognising that reviewers can correct incorrect calls but may also damage correct ones. This highlights the importance of measuring the quality of interventions rather than relying solely on final task accuracy. However, reviewing every provisional call introduces additional inference costs.

ToolTree \cite{tooltree} explores tool planning through Monte Carlo Tree Search, combining pre-execution evaluation with feedback from actual execution outcomes. Although this enables the exploration of alternative trajectories and execution-aware corrections, repeated evaluations introduce additional computational overhead.

\subsection{Research Gap}

Existing approaches demonstrate the benefits of structured planning, external verification, and execution feedback. However, several challenges remain: the cost of repeatedly invoking large reviewer models, the possibility of harmful interventions, and the limited investigation of how plan representation affects verification reliability.

Our work explores these challenges through typed intermediate representations and lightweight, probability-based verification. By invoking a larger model only when the verifier identifies a potential problem, we investigate whether competitive tool-calling performance can be achieved with lower computational overhead and fewer harmful interventions.

\section{Dataset Created / Used}
\label{sec:data}

\subsection{Benchmark Evaluation}
\label{sec:benchmarks}

We evaluate our approach on four established benchmarks covering function calling, multi-step planning, and multi-turn tool use.\\
\\
\textbf{BFCL\cite{bfcl}} evaluates single-turn function calling, including single, multiple, and parallel tool calls, as well as irrelevance detection. It includes Non-Live curated tools and Live user-contributed APIs.\\
\\
\textbf{TaskBench\cite{taskbench}}evaluates multi-step tool planning across HuggingFace (HF), Multimedia (MM), and DailyLife (DL) domains.\\
\\
\textbf{UltraTool\cite{ultratool}} evaluates tool selection and dependency prediction on real-world multi-step user queries.\\
\\
\textbf{$\tau^2$-bench\cite{tau2bench}} evaluates multi-turn tool use in airline, retail, and telecom customer-service scenarios, where agents interact with simulated users while following domain policies.


\begin{table}[H]
\centering
\tabsetup
\begin{tabular}{@{}l r l l@{}}
\toprule
\textbf{Benchmark} & \textbf{Tasks} & \textbf{Metrics} & \textbf{Baseline} \\
\midrule
BFCL Non-Live & 1,240 & AST accuracy, irrelevance & Reinforced Agent \\
BFCL Live & 2,195 & AST accuracy, irrelevance & Reinforced Agent \\
TaskBench (HF/MM/DL) & 500 each & Node F1, link F1, plan accuracy & GNNVerifier \\
UltraTool & 500 & Node F1, link F1, plan accuracy & GNNVerifier \\
$\tau^2$-bench & 278 & Episode pass rate & Reinforced Agent \\
\bottomrule
\end{tabular}
\caption{Summary of evaluation benchmarks.}
\label{tab:bench}
\end{table}

\subsection{LoRA Planner Training Data}
\label{sec:loradata}

The base planners often select incorrect tools, miss dependencies, or make unnecessary tool calls. To address these issues, we construct a common dataset of approximately 20K examples covering function calling, irrelevance detection, multi-step planning, and multi-turn interactions for LoRA fine-tuning.

\paragraph{Sources.}
We combine xLAM/APIGen, ToolACE \cite{toolace}, Hermes, Seal-Tools, ToolBench, ToolHop, GSM8K calculator chains, and multi-turn dialogues from SGD and ABCD. All examples are converted into typed IR.

\paragraph{Plan Generation and Validation.}
For single-turn sources, IR plans are generated using code or Qwen3.8-27B. For SGD and ABCD, recorded conversations and API calls are converted into IR plans. Qwen3.8-27B judges generated plans (1--5), retaining scores $\geq 4$ and correcting scores of 2--3 for re-evaluation. It also assigns tool safety labels and request domains.

\paragraph{Target Selection.}
The base planner generates an IR prediction for each example, which is compared with the gold plan using deterministic checks on tools, arguments, and dependencies. Incorrect predictions use gold plans as targets, while correct predictions retain their own outputs. The dataset contains 12,809 gold-target and 7,018 self-target examples.

Table~\ref{tab:loradata} summarizes the dataset composition.

\begin{table}[H]
\centering
\tabsetup
\begin{tabular}{@{}l r@{}}
\toprule
\textbf{Source} & \textbf{Examples (4B)} \\
\midrule
xLAM\cite{xlam} / APIGen\cite{apigen} & 2,990 \\
SGD\cite{Sgd} & 2,700 \\
ToolACE\cite{toolace} & 2,632 \\
ABCD\cite{abcd} & 2,486 \\
Seal-Tools\cite{sealtools} & 2,200 \\
GSM8K chains\cite{gsm8k} & 2,148 \\
ToolBench\cite{toolbench} & 1,813 \\
Hermes\cite{hermes} & 1,218 \\
xLAM irrelevance\cite{xlam_irr} & 717 \\
ToolHop\cite{ToolHop} & 508 \\
Model-written chains & 415 \\
\midrule
\textbf{Total} & \textbf{19,827} \\
\bottomrule
\end{tabular}
\caption{Composition of the LoRA training dataset (source counts).}
\label{tab:loradata}
\end{table}

\paragraph{Training Setup.}
We fine-tune the planner using LoRA while keeping the base model weights frozen. The system and user prompts serve as input, with loss applied only to the generated IR plan. Training uses rank 16, $\alpha=32$, dropout 0.05, and one epoch.

\section{Methodology}
\label{sec:method}
We propose a cheap and lightweight verifier before the plan passes to the main LLM, so that the larger model is called only when it is needed.

\subsection{Overview}
A user request and the tool list are given to a planner (Qwen3-4B), which
writes a typed IR plan. The plan is checked by JEV\cite{jev} before anything
runs. If JEV flags it, or a structural check finds a dangling reference or a
cycle, a 27B editor receives the plan together with the verdict and returns a corrected plan in the same format; this repeats at most twice. The accepted plan is executed in dependency-aware waves. After each wave, JEV classifies every step's output, and only flagged steps (or steps whose tool call failed) are sent to a 27B judge. The judge sees the full IR, the status of the executed steps and the flags, and returns a local patch. Only the patched steps and their descendants run again, and outputs that already passed are reused from a per-task cache. The 27B model is therefore called only when the light-weight verifier or a tool error gives a reason to.

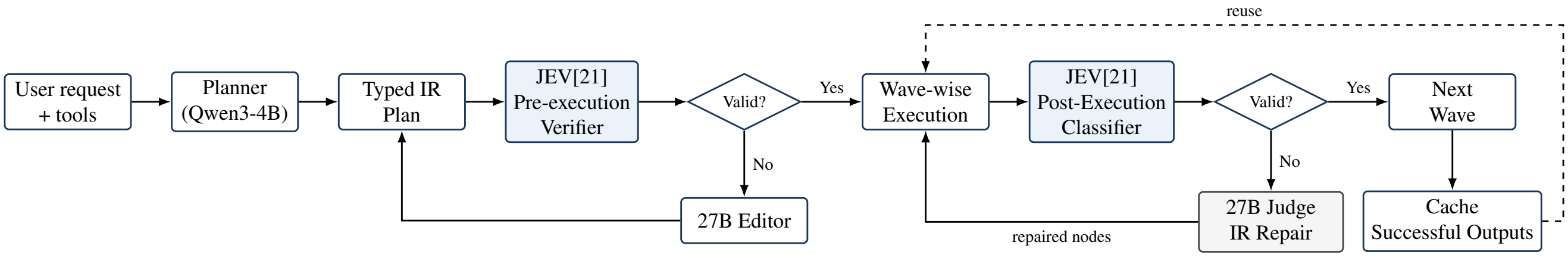
\begin{figure}[H]
\centering

\resizebox{\textwidth}{!}{%
\begin{tikzpicture}[
    node distance=0.55cm and 0.65cm,
    box/.style={
        rectangle, rounded corners=2pt, draw=darkblue, thick,
        align=center, minimum width=2.1cm, minimum height=0.75cm,
        font=\small
    },
    verifier/.style={
        rectangle, rounded corners=2pt, draw=darkblue, fill=lightblue,
        thick, align=center, minimum width=2.2cm, minimum height=0.8cm,
        font=\small
    },
    judge/.style={
        rectangle, rounded corners=2pt, draw=darkgray, fill=lightgray,
        thick, align=center, minimum width=2.4cm, minimum height=0.8cm,
        font=\small
    },
    decision/.style={
        diamond, draw=darkblue, thick, align=center, aspect=2,
        font=\scriptsize
    },
    arrow/.style={
        -{Latex[length=2mm]}, thick
    }
]

\node[box] (query) {User request\\ + tools};
\node[box, right=of query] (llm) {Planner\\(Qwen3-4B)};
\node[box, right=of llm] (ir) {Typed IR\\Plan};
\node[verifier, right=of ir] (pre) {JEV\cite{jev} \\Pre-execution\\Verifier};
\node[decision, right=of pre, xshift=0.15cm] (approve) {Valid?};
\node[box, right=1.0cm of approve] (wave) {Wave-wise\\Execution};
\node[verifier, right=of wave] (classifier) {JEV\cite{jev} \\Post-Execution\\Classifier};
\node[decision, right=of classifier] (tag) {Valid?};
\node[box, right=1.0cm of tag] (next) {Next\\Wave};

\node[box, below=1.1cm of approve] (edit) {27B Editor};
\node[judge, below=1.0cm of tag] (llmjudge) {27B Judge\\IR Repair};
\node[box, below=1.0cm of next] (cache) {Cache\\Successful Outputs};

\draw[arrow] (query) -- (llm);
\draw[arrow] (llm) -- (ir);
\draw[arrow] (ir) -- (pre);
\draw[arrow] (pre) -- (approve);
\draw[arrow] (approve) -- node[above,font=\scriptsize]{Yes} (wave);
\draw[arrow] (wave) -- (classifier);
\draw[arrow] (classifier) -- (tag);
\draw[arrow] (tag) -- node[above,font=\scriptsize]{Yes} (next);
\draw[arrow] (next) -- (cache);

\draw[arrow] (approve) -- node[right,font=\scriptsize]{No} (edit);
\draw[arrow] (tag) -- node[right,font=\scriptsize]{No} (llmjudge);

\draw[arrow] (edit.west) -| (ir.south);

\draw[arrow] (llmjudge.west) -| (wave.south)
     node[pos=0.25, below, font=\scriptsize]{repaired nodes};

\draw[arrow, dashed] (cache.east) -- ++(0.35,0)
     |- ([yshift=8mm]wave.north)
     node[pos=0.75, above, font=\scriptsize]{reuse}
     -- (wave.north);

\end{tikzpicture}%
}

\caption{
Execution-aware verification and recovery pipeline. The 27B model is called only when JEV\cite{jev} flags a plan or a step output.
}
\label{fig:architecture}

\end{figure}

\subsection{Typed IR}
\label{sec:typed-ir}

A plan is usually written either as free text or as a JSON structure, and a
graph is itself a JSON structure with extra constraints: nodes and directed
edges. We propose a \emph{typed IR} that sits between these. Each line of the
plan is a plain tool call, but every step also follows a fixed JSON schema, so a
rule-based parser can convert it to JSON and back without an LLM. Each step is
an object with the fields in Table~\ref{tab:fields}. 

\begin{table}[t]
\centering
\tabsetup\footnotesize
\begin{tabular}{@{}lp{0.74\linewidth}@{}}
\toprule
\textbf{Field} & \textbf{Meaning} \\
\midrule
\texttt{id}, \texttt{tool}   & Step name (e.g.\ \texttt{s1}) and the tool to call. \\
\texttt{args}    & Literal values, or a reference \texttt{\{"\$ref": "s1", "path": "first.id"\}} to an earlier step's output. A \texttt{\$ref} is the only way data flows between steps. \\
\texttt{after}   & All steps this step depends on, including those used in a \texttt{\$ref}. Parallel waves are derived from it. \\
\texttt{returns} & Declared return type, e.g.\ \texttt{list[Flight]} or \texttt{bool}. \\
\texttt{when}    & Optional condition \texttt{\{ref, equals\}}: run only if the referenced output equals the value. \\
\texttt{safety}  & \texttt{safe} or \texttt{danger}; \texttt{danger} marks side effects that cannot be undone (booking, paying, sending). \\
\bottomrule
\end{tabular}
\caption{Fields of a typed IR step.}
\label{tab:fields}
\end{table}

The same plan can be shown to a checker as compact text, one line per step
(\texttt{ir\_text}): \texttt{s3 = send\_alert(reason="low balance") if s2 after s2 -> Sent [safe]}.
Dependencies, branches and the safety tag stay visible on a single line.

\subsection{Plan formats compared}
\label{sec:plan-formats}

We compare formats on the same executor; each is parsed into the same internal plan object, so only the representation changes. The \emph{graph} format follows GNNVerifier: a node list, an edge list and \texttt{\{\{s1\}\}} placeholders, with no return types, safety tags or conditions. The \emph{free-text} format is a fixed numbered-sentence template read by a regular-expression parser, with dependencies stated in words. Appendix~\ref{app:formats} shows all three formats for one example (\emph{``Check my balance; if it is below 100 send a low-balance alert, otherwise a confirmation''}). Table~\ref{tab:formats} (Appendix) summarizes what each can express.

\subsection{JEV-based verification and recovery}

JEV\cite{jev} is a decision-only model: given a state and a set of labelled
options, it returns a probability for each option and generates no free text. We use it as a lightweight gate in front of the 27B model at two points (Appendix Fig.~\ref{fig:jev}).

\paragraph{Pre-execution check.}
JEV receives the user request, the tool list and the plan, and answers
\textsc{Okay} or \textsc{Error}. The plan is flagged when
$1-P(\textsc{Okay})\ge 0.5$. A flagged plan, or one with a structural error, goes
to the 27B editor, which keeps the correct steps and rewrites the rest. This
loop runs at most twice. If the plan is still flagged afterwards it is executed
as it stands; only a structurally invalid plan ends the task. The plan can be
shown to JEV either as IR JSON or as compact text, one line per step
(\texttt{ir\_text}), which keeps dependencies, branches and the safety tag
visible on a single line.

\paragraph{Post-execution check.}
After each wave, JEV checks every successful step separately. Its input is the
user request, the step's tool, declared return type and description, the
\emph{resolved} arguments and the tool output. Resolved arguments already contain
the values produced by upstream steps, so JEV needs neither the whole IR nor the
parent steps, which keeps the input short. It answers \textsc{Okay},
\textsc{Error} or \textsc{NeedsFormatChange}. A step whose tool call raised an
error skips JEV and is flagged directly. Optionally, only steps tagged
\texttt{danger} are checked (\emph{danger-only post-checks}), because errors in
irreversible steps are the costly ones.

\paragraph{Judge and repair.}
Flagged steps go to the 27B judge together with the full IR and the status of
all executed steps. It returns one of \emph{repair}, \emph{retry},
\emph{false alarm} or \emph{abort}, with edit, replace, remove or add operations
on individual steps. At most three repairs are made per task.

\subsection{Execution engine}

Waves are computed deterministically from the plan: a step with no dependencies is in wave~0, and every other step is placed one wave after its latest dependency, where dependencies come from \texttt{\$ref} arguments, \texttt{after} and \texttt{when}. All steps of a wave run in parallel, as in dependency-graph executors such as LLMCompiler \cite{kim2024llmcompilerparallelfunction}. A step is skipped without a tool call if its  \texttt{when} condition is false or an upstream step failed. Each task has an in-memory cache from a hash of the tool name and its resolved arguments to the tool output. Only outputs that passed the check, or that the judge cleared, are stored. After a repair, only the patched steps and their descendants return to pending; each looks up its key in the cache before calling the tool, so a step whose inputs did not change is not called again. The cache saves tool calls and time; it does not store LLM context.

\section{Results and Analysis}
\label{sec:results}

\subsection{Baselines}
\label{sec:baselines}

\textbf{Reinforced Agent (RA)} \cite{reinforcedagent}: a GPT-4o agent whose provisional tool calls are checked on every call by a reviewer (GPT-4o or o3-mini), about 1.33 reviewer calls per BFCL task. It is the baseline for BFCL and $\tau^2$-bench; its best BFCL Non-Live row reaches 91.8 accuracy with 11.7\% harm, and harm is 14.2\% in its first version.

\textbf{GNNVerifier} \cite{gnnverifier}: a GPT-4o planner whose plan is scored as an attributed graph by a graph neural network before execution, with Refine, VeriCoder and VeriPlan as further baselines. It is the baseline for TaskBench and UltraTool, and it checks the plan only before execution.

\subsection{Main results}
\label{sec:ours}

\begin{table*}[t]
\centering
\scriptsize
\setlength{\tabcolsep}{6pt}
\renewcommand{\arraystretch}{1.12}
\begin{tabular}{@{}l cccc cccc@{}}
\toprule
& \multicolumn{4}{c}{\textbf{Non-Live}}
& \multicolumn{4}{c}{\textbf{Live}} \\
\cmidrule(lr){2-5}\cmidrule(lr){6-9}
\textbf{System}
& Acc & Irrel. & Help\,:\,Harm & Reviewer
& Acc & Irrel. & Help\,:\,Harm & Reviewer \\
\midrule
RA: GPT-4o, no reviewer
& 90.9 & 84.9 & -- & --
& 79.2 & 77.6 & -- & -- \\
RA: + GPT-4o reviewer (v1)
& 89.5 & 90.0 & 2.1\,:\,1 & 1.33
& 77.5 & 82.2 & -- & 1.33 \\
RA: + GPT-4o reviewer (v2)
& 91.0 & \second{90.4} & 2.7\,:\,1 & 1.33
& 79.3 & 76.4 & -- & 1.33 \\
RA: + o3-mini reviewer
& \second{91.8} & \best{91.0} & 3.1\,:\,1 & 1.33
& \second{79.6} & 80.8 & -- & 1.33 \\
\midrule
Ours 4B, JEV
& 91.2 & 89.6 & \best{9.1\,:\,1} & 0.14
& 78.5 & \best{86.2} & \best{18.6\,:\,1} & 0.50 \\
$^{*}$\,Ours 4B + LoRA, OpenJev
& \best{94.9} & 88.3 & \second{3.2\,:\,1} & 0.10
& \best{81.7} & \second{85.4} & \second{5.9\,:\,1} & 0.37 \\
\bottomrule
\end{tabular}
\caption{BFCL v3 results (Non-Live: 1,240 tasks; Live: 2,195 tasks). RA numbers are from~\cite{reinforcedagent} (Tables 2, 6, 7).
Acc = relevance suite (Non-Live: mean of simple, multiple, parallel, parallel-multiple; Live: ours is the mean of simple and multiple).
\textbf{Bold} = best, \underline{underlined} = second best.
Help\,:\,Harm = tasks the review fixed per task it broke. Reviewer = big-model calls per task.
$^{*}$\,Uses OpenJev~\cite{openjev}.}
\label{tab:bfcl_results}
\end{table*}
\begin{table*}[t]
\centering
\scriptsize
\setlength{\tabcolsep}{6pt}
\renewcommand{\arraystretch}{1.12}
\begin{tabular}{@{}l ccc ccc ccc@{}}
\toprule
& \multicolumn{3}{c}{\textbf{HuggingFace}}
& \multicolumn{3}{c}{\textbf{Multimedia}}
& \multicolumn{3}{c}{\textbf{DailyLife}} \\
\cmidrule(lr){2-4}\cmidrule(lr){5-7}\cmidrule(lr){8-10}
\textbf{System}
& Node & Link & Acc
& Node & Link & Acc
& Node & Link & Acc \\
\midrule
GPT-4o, no verifier
& 79.6 & 55.3 & 34.2
& 85.9 & 64.4 & 49.6
& 97.1 & \second{84.2} & \second{72.8} \\
GPT-4o + Refine
& 78.4 & 52.9 & 31.2
& 87.0 & 66.0 & 48.4
& 96.9 & 60.1 & 48.2 \\
GPT-4o + VeriCoder
& 79.8 & 55.5 & 34.0
& 86.7 & 66.2 & 50.7
& \second{97.4} & 56.8 & 46.8 \\
GPT-4o + VeriPlan
& 79.6 & 56.0 & 34.8
& 86.7 & 66.1 & 51.6
& 97.1 & \second{84.2} & \second{72.8} \\
GPT-4o + GNNVerifier
& \best{82.8} & 60.7 & 43.8
& 88.1 & 70.7 & 58.6
& \best{97.5} & \best{87.5} & \best{78.8} \\
\midrule
Ours 4B, JEV
& 79.7 & 67.1 & 51.4
& 89.3 & 76.5 & 64.2
& 92.1 & 73.5 & 58.2 \\
Ours 4B + LoRA, JEV
& 80.1 & 67.6 & 52.0
& 90.6 & 78.0 & 66.6
& 93.2 & 74.0 & 58.2 \\
$^{*}$\,Ours 4B + LoRA, OpenJev
& 78.8 & 67.3 & 51.6
& \second{90.7} & 78.4 & \second{66.8}
& 93.3 & 73.9 & 60.2 \\
Ours 27B, JEV
& 81.5 & 69.6 & 53.4
& \second{90.7} & \second{79.4} & \second{66.8}
& 93.3 & 81.8 & 68.2 \\
Ours 27B + LoRA, JEV
& \second{82.2} & \second{70.0} & \best{55.0}
& \best{90.8} & 79.3 & \second{66.8}
& 93.6 & 82.1 & 68.8 \\
$^{*}$\,Ours 27B + LoRA, OpenJev
& 80.9 & \best{70.7} & \second{54.8}
& \second{90.7} & \best{80.1} & \best{68.6}
& 93.6 & 81.7 & 68.6 \\
\bottomrule
\end{tabular}
\caption{TaskBench results across HuggingFace, Multimedia, and DailyLife (500 tasks per domain). \textbf{Bold} = best, \underline{underlined} = second best.
$^{*}$\,Uses OpenJev}
\label{tab:taskbench_results}
\end{table*}

\begin{table}[t]
\centering
\small
\setlength{\tabcolsep}{6pt}
\renewcommand{\arraystretch}{1.15}
\begin{tabular}{@{}l ccc cc@{}}
\toprule
\textbf{System}
& \textbf{Node} & \textbf{Link} & \textbf{Acc}
 & \textbf{Reviewer} \\
\midrule
GPT-4o, Direct
& 73.1 & 46.4 & 36.8 & -- \\
GPT-4o + GNNVerifier
& 76.9 & 52.8 & 42.8 & -- \\
Qwen3-235B, Direct
& 64.8 & 37.7 & 31.2 & -- \\
Qwen3-235B + GNNVerifier
& 72.8 & 45.2 & 37.5 & -- \\
\midrule
Ours 4B, JEV
& \best{83.1} & \second{60.6} & \second{49.2}
 & 0.80 \\
Ours 27B, JEV
& \second{81.1} & \best{62.8} & \best{52.0}
 & 0.50 \\
\bottomrule
\end{tabular}
\caption{UltraTool results on 500 chain tasks. \textbf{Bold} = best, \underline{underlined} = second best.}
\label{tab:ultratool_results}
\end{table}

\begin{table}[t]
\centering
\small
\setlength{\tabcolsep}{7pt}
\renewcommand{\arraystretch}{1.15}
\begin{tabular}{@{}l cccc@{}}
\toprule
\textbf{System}
& \textbf{Airline} & \textbf{Retail}
& \textbf{Telecom} & \textbf{Average} \\
\midrule
RA: GPT-4o base
& 42.0 & 62.9 & 41.2 & 48.7 \\
RA: GPT-4o + reviewer
& 40.7 & 62.6 & \best{64.0} & \second{55.8} \\
\midrule
Ours 4B, JEV
& 48.0 & 41.2 & 31.6 & 40.3 \\
$^{*}$\,Ours 4B + LoRA, OpenJev
& 40.7 & 50.0 & 40.9 & 43.9 \\
Ours 27B, JEV
& \second{49.3} & \second{64.9} & 50.0 & 54.7 \\
$^{*}$\,Ours 27B + LoRA, OpenJev
& \best{61.3} & \best{66.1} & \second{59.6} & \best{62.3} \\
\bottomrule
\end{tabular}
\caption{$\tau^2$-bench pass rates on airline (50), retail (114) and telecom (114) tasks.
\textbf{Bold} = best, \underline{underlined} = second best.
$^{*}$\,Uses OpenJev.
Ours 27B, JEV airline is also the mean of 3 runs; other cells are 1 run.}
\label{tab:tau2_results}
\end{table}

\paragraph{BFCL.}
On Non-Live our 4B planner is 0.6 points below the best published system (91.2 vs.\ 91.8), with 0.6\% harm against 11.7\% and 9.5$\times$ fewer big-model calls (0.14 vs.\ 1.33 per task). A small planner with a lightweight gate therefore comes close to a system that reviews every call with a large model. On Live it is within the paper's accuracy range (78.5 vs.\ 77.8--80.6) and higher on irrelevance (86.2 vs.\ 76.4--82.2). On the same pipeline a typed IR plan is also broken less often than a graph plan (Non-Live harm 0.6\% vs.\ 1.4\%; Appendix~\ref{app:ablations}).

\paragraph{TaskBench and UltraTool.}
With a 27B planner we beat GPT-4o + GNNVerifier on HuggingFace (53.4 vs.\ 43.8) and Multimedia (66.8 vs.\ 58.6), with higher link F1 in both, and trail on DailyLife (68.2 vs.\ 78.8). The 4B planner also beats it on HuggingFace (51.4) and Multimedia (64.2). A fresh 500-task DailyLife sample gives 59.4 (4B) and 74.0 (27B). On UltraTool we reach 52.0 against 42.8, but our planner sees 3 retrieved examples while the paper's Direct baseline sees one fixed example, and the 27B runs crash on 12--13 tasks when the 260-tool catalogue plus the editor prompt exceeds the 16k context; these count as failures. Here review harms more than it helps (harm 5.4\% vs.\ help 2.8\% for the 4B).

\paragraph{$\tau^2$-bench.}
With the hosted JEV, the 27B pipeline beats the GPT-4o base agent in all three domains and the paper's reviewer rows on airline and retail, but trails on telecom (50.0 vs.\ 64.0), where the agent must guide the user through device troubleshooting. Retail setup G (3 trials) scored 48.5 $\pm$ 5.4 against 64.9 for the single-run setups F and H, so the retail result is likely optimistic. JEV's whole-plan verdict is near chance on write plans (AUC 0.43 / 0.52 / 0.57), so on $\tau^2$ the cost cut is safe but JEV adds little accuracy.

\paragraph{LoRA.}
On its own, LoRA raises the 4B planner strongly (TaskBench DailyLife +14.6, Multimedia +12.6, HuggingFace +6.0; BFCL Live +11.0, Non-Live +4.8) and helps the 27B on TaskBench and NESTFUL (+3.6), but not on BFCL or UltraTool (Appendix Table~\ref{tab:lora}). In the full pipeline the gain is largest on $\tau^2$: with OpenJev the 27B average rises from 53.9 to 62.3, the best average in the table, and the 4B average from 36.9 to 43.9. On TaskBench the gain after review is small (0.0 to +2.6 points). On BFCL the LoRA gives the best accuracy (Non-Live 94.9, Live 81.7), but a better planner leaves less for the reviewer to fix (Non-Live help falls from 6.0\% to 2.1\%) and Live false interventions rise from 3.2\% to 8.9\%.

\subsection{Efficiency and failure cases}

\paragraph{Cost.}
The gate keeps big-model use low on BFCL (0.14 Non-Live, 0.50 Live calls per task) and $\tau^2$ (0.06--0.48 per episode), at a JEV cost below \$0.002 per task and 1.2--1.7 s per BFCL task (Table~\ref{tab:cost}, Appendix). On TaskBench and UltraTool big calls are higher (0.4--1.6 per task) because JEV raises many false alarms on multi-step plans (46--77\% on TaskBench HuggingFace and Multimedia, 14--15\% on DailyLife).

\paragraph{Failure cases.}
On the old IR (Appendix~\ref{app:fail}), the gate missed a wrong plan in 89 of 108 Non-Live and 190 of 326 Live relevance failures, and in 85 of 117 flagged Live cases the editor emptied the plan. JEV flagged almost every correct empty plan (100\% Non-Live, 99.4\% Live), so each correct ``no tool'' answer cost two editor rounds; this led to the v2 pre-check used in the final BFCL runs. The base planner's main errors are calling a tool when none is needed (71 of 136 Live failures) and wrong argument values (64). On $\tau^2$, 664 of 818 wrong write steps used invented argument values before earlier tool results were shown.
\section{Ablations}
\label{sec:ablations}

\paragraph{With and without the reviewer.}
The main ablation removes the review step. The \emph{without} column is the planner's first plan; the \emph{with} column is the final result after the JEV check and the 27B editor and judge (Table~\ref{tab:review}).

\begin{table}[t]
\centering
\tabsetup
\begin{tabular}{@{}l c c c r@{}}
\toprule
\textbf{Benchmark (metric)} & \textbf{Planner} & \textbf{Without} & \textbf{With} & $\Delta$ \\
\midrule
BFCL Non-Live (acc.) & 4B & 90.4 & 91.2 & $+0.8$ \\
BFCL Non-Live (irrel.) & 4B & 65.4 & 89.6 & $+24.2$ \\
BFCL Live (irrel.) & 4B & 54.1 & 86.2 & $+32.1$ \\
\midrule
TaskBench HF (plan acc.) & 4B / 27B & 49.0 / 56.2 & 51.4 / 53.4 & $+2.4$ / $-2.8$ \\
TaskBench MM (plan acc.) & 4B / 27B & 60.6 / 68.6 & 64.2 / 66.8 & $+3.6$ / $-1.8$ \\
TaskBench DL (plan acc.) & 4B / 27B & 54.8 / 67.8 & 58.2 / 68.2 & $+3.4$ / $+0.4$ \\
UltraTool (plan acc.) & 4B / 27B & 51.8 / 53.6 & 49.2 / 52.0 & $-2.6$ / $-1.6$ \\
\midrule
$\tau^2$ airline (pass \%) & 27B & 48.0 & 49.3 & $+1.3$ \\
$\tau^2$ retail (pass \%) & 27B & 57.0 & 64.9 & $+7.9$ \\
$\tau^2$ telecom (pass \%) & 27B & 43.0 & 50.0 & $+7.0$ \\
\bottomrule
\end{tabular}
\caption{Effect of the reviewer on the same planner. 
}
\label{tab:review}
\end{table}

Review helps most where the planner is weak or has to abstain. On BFCL it lifts irrelevance from 65.4 to 89.6 (Non-Live) and from 54.1 to 86.2 (Live), because the planner calls a tool when none fits and the gate catches this; it adds 0.8 points of accuracy on Non-Live. It helps the 4B planner on every TaskBench domain (+2.4 to +3.6), and the 27B planner on $\tau^2$ retail (+7.9) and telecom (+7.0). The airline gain (+1.3) is within the spread of its three trials (52.0 / 48.0 / 48.0), and the retail gain is likely optimistic (Section~\ref{sec:ours}).

Review does not help a strong planner on multi-step plans. The 27B planner loses 2.8 and 1.8 points on TaskBench HuggingFace and Multimedia, and both planners lose accuracy on UltraTool ($-2.6$ and $-1.6$). In these cases JEV flags many correct plans (false alarms of 46\% and 69\% for the 27B on HuggingFace and Multimedia), and the editor changes or reorders chains that were already right, which mainly hurts link F1. Review pays when the planner leaves clear errors for a cheap gate to find; for a strong planner on multi-step plans it can cost accuracy, which is why we report help and harm and not accuracy alone.

Further ablations are in Appendix~\ref{app:ablations}: the hosted JEV against the open OpenJev\cite{openjev}, typed IR against graph plans and the JSON view against the text view, the prompt setups, and the threshold, post-check and $\tau^2$ fixes.

\section{Conclusions}
\label{sec:conclusions}


We asked whether a small planner, guided by a cheap verifier, can match tool-calling systems that rely on a large reviewer, and whether the way a plan is written changes how safely it can be checked. Our results answer yes to both, in three findings.

\begin{itemize}
    \item \textbf{Small LLMs give similar performance to larger models with JEV.} With JEV\cite{jev} deciding when a larger model is needed, a 4B planner reaches 91.2 relevance on BFCL Non-Live\cite{bfcl} against 91.8 for GPT-4o\cite{openai2024gpt4ocard} with an o3-mini\cite{o3mini} reviewer, and LoRA tuning lifts it to 94.9. Similar behaviour is seen on TaskBench\cite{taskbench} and $\tau^2$-bench \cite{tau2bench}.
    \item \textbf{IR representation is better than graphs and free text.} On the same pipeline, typed IR is broken less by the reviewer than a graph plan (help:harm 9.1:1 vs.\ 3.7:1); free text was compared only in our mid-term runs.
    \item \textbf{Fewer LLM calls, lower cost.} Because the 27B model runs only when JEV flags a plan or step, reviewer calls fall from 1.33 to 0.14 per task (9.5$\times$ fewer), and harm from 11.7\% to 0.6\%.
\end{itemize}

Our contribution is a JEV-based architecture over typed IR plans, together with a 19K-plan dataset for fine-tuning the planner. The broader lesson is that reliable tool calling does not need a large model at every step: a small planner, a typed plan and a probabilistic gate give comparable accuracy with cheaper and more predictable verification, which matters wherever actions are costly or hard to undo. The reviewer can still edit correct plans (Section~\ref{sec:limitations}), so selective review should be judged by help and harm, not accuracy alone.

\section{Limitations}
\label{sec:limitations}

\subsection{Limitations}

\textbf{The reviewer LLM is not good enough.} The 27B editor sometimes edits a correct plan (harm 0.6 to 1.5\% on BFCL), and for strong planners on TaskBench and UltraTool the planner's own plan is better. This bounds our claim without undoing it: harm stays far below the 11.7\% of the GPT-4o + o3-mini system.

\textbf{The benchmarks do not stress the architecture.} They are short and mostly chain-shaped, so long dependent chains, danger steps and planted errors are rare. Most runs are single trials and some comparisons are not like-for-like. The BFCL gaps (9.5$\times$ fewer calls, 19$\times$ less harm) are still well beyond the trial spread we measured.

\subsection{Future Work}

\begin{enumerate}
    \item \textbf{Proprietary planner and reviewer.} We used only open models. A stronger reviewer should reduce harm, and a stronger planner shows whether the gain widens with model quality.
    \item \textbf{A new stress-test benchmark} with long dependent chains, danger steps and planted errors, run with repeated trials.
\end{enumerate}


\bibliographystyle{plain}
\bibliography{references
}

@misc{jev,
  author       = {{TypeSafe AI}},
  title        = {Introducing System One Models and {JEV}},
  howpublished = {\url{https://typesafe.ai/blog/introducing-system-one-models-and-jev}},
  note         = {TypeSafe AI Blog}
}

@misc{gnnverifier,
  author = {Hao, Yu and Wang, Qiuyu and Yang, Cheng and Li, Yawen and Zhang, Zhiqiang and Shi, Chuan},
  title  = {{GNNVerifier}: Graph-based Verifier for {LLM} Task Planning},
  year   = {2026}
}

@misc{qwen38,
    title = {{Qwen3.8-Max}: A New Bar for Coding and Cowork},
    url = {https://qwen.ai/blog?id=qwen3.8},
    author = {{Qwen Team}},
    month = {August},
    year = {2026}
}

@misc{reinforcedagent,
  author = {Ta, A. and Zhu, J. and Shayandeh, S.},
  title  = {Reinforced Agent: Inference-Time Feedback for Tool-Calling Agents},
  year   = {2026}
}

@misc{tau2bench,
  author = {Barres, Victor and Dong, Hanlong and Ray, Sanjay and Si, Xian and Narasimhan, Karthik},
  title  = {Evaluating Conversational Agents in a Dual-Control Environment},
  year   = {2025}
}

@misc{ultratool,
      title={Planning, Creation, Usage: Benchmarking LLMs for Comprehensive Tool Utilization in Real-World Complex Scenarios}, 
      author={Shijue Huang and Wanjun Zhong and Jianqiao Lu and Qi Zhu and Jiahui Gao and Weiwen Liu and Yutai Hou and Xingshan Zeng and Yasheng Wang and Lifeng Shang and Xin Jiang and Ruifeng Xu and Qun Liu},
      year={2024},
      eprint={2401.17167},
      archivePrefix={arXiv},
      primaryClass={cs.CL},
      url={https://arxiv.org/abs/2401.17167}, 
}

@article{xlam,
  title={APIGen: Automated Pipeline for Generating Verifiable and Diverse Function-Calling Datasets},
  author={Liu, Zuxin and Hoang, Thai and Zhang, Jianguo and Zhu, Ming and Lan, Tian and Kokane, Shirley and Tan, Juntao and Yao, Weiran and Liu, Zhiwei and Feng, Yihao and others},
  journal={arXiv preprint arXiv:2406.18518},
  year={2024}
}

@misc{apigen,
      title={APIGen: Automated Pipeline for Generating Verifiable and Diverse Function-Calling Datasets}, 
      author={Zuxin Liu and Thai Hoang and Jianguo Zhang and Ming Zhu and Tian Lan and Shirley Kokane and Juntao Tan and Weiran Yao and Zhiwei Liu and Yihao Feng and Rithesh Murthy and Liangwei Yang and Silvio Savarese and Juan Carlos Niebles and Huan Wang and Shelby Heinecke and Caiming Xiong},
      year={2024},
      eprint={2406.18518},
      archivePrefix={arXiv},
      primaryClass={cs.CL},
      url={https://arxiv.org/abs/2406.18518}, 
}

@inproceedings{Sgd,
  title={Towards scalable multi-domain conversational agents: The schema-guided dialogue dataset},
  author={Rastogi, Abhinav and Zang, Xiaoxue and Sunkara, Srinivas and Gupta, Raghav and Khaitan, Pranav},
  booktitle={Proceedings of the AAAI Conference on Artificial Intelligence},
  volume={34},
  number={05},
  pages={8689--8696},
  year={2020}
}

@misc{Toolace,
      title={ToolACE: Winning the Points of LLM Function Calling}, 
      author={Weiwen Liu and Xu Huang and Xingshan Zeng and Xinlong Hao and Shuai Yu and Dexun Li and Shuai Wang and Weinan Gan and Zhengying Liu and Yuanqing Yu and Zezhong Wang and Yuxian Wang and Wu Ning and Yutai Hou and Bin Wang and Chuhan Wu and Xinzhi Wang and Yong Liu and Yasheng Wang and Duyu Tang and Dandan Tu and Lifeng Shang and Xin Jiang and Ruiming Tang and Defu Lian and Qun Liu and Enhong Chen},
      year={2024},
      eprint={2409.00920},
      archivePrefix={arXiv},
      primaryClass={cs.LG},
      url={https://arxiv.org/abs/2409.00920}, 
}

@inproceedings{abcd,
    title = "Action-Based Conversations Dataset: A Corpus for Building More In-Depth Task-Oriented Dialogue Systems",
    author = "Chen, Derek and
        Chen, Howard and
        Yang, Yi and
        Lin, Alex and
        Yu, Zhou",
    booktitle = "Proceedings of the 2021 Conference of the North American Chapter of the Association for 
    	Computational Linguistics: Human Language Technologies, {NAACL-HLT} 2021",
    month = jun,
    year = "2021",
    address = "Online",
    publisher = "Association for Computational Linguistics",
    url = "https://www.aclweb.org/anthology/2021.naacl-main.239",
    pages = "3002--3017"
}

@misc{sealtools,
      title={Seal-Tools: Self-Instruct Tool Learning Dataset for Agent Tuning and Detailed Benchmark}, 
      author={Mengsong Wu and Tong Zhu and Han Han and Chuanyuan Tan and Xiang Zhang and Wenliang Chen},
      year={2024},
      eprint={2405.08355},
      archivePrefix={arXiv},
      primaryClass={cs.CL},
      url={https://arxiv.org/abs/2405.08355}, 
}

@article{gsm8k,
  title={Training Verifiers to Solve Math Word Problems},
  author={Cobbe, Karl and Kosaraju, Vineet and Bavarian, Mohammad and Chen, Mark and Jun, Heewoo and Kaiser, Lukasz and Plappert, Matthias and Tworek, Jerry and Hilton, Jacob and Nakano, Reiichiro and Hesse, Christopher and Schulman, John},
  journal={arXiv preprint arXiv:2110.14168},
  year={2021}
}

@misc{toolbench,
      title={StableToolBench: Towards Stable Large-Scale Benchmarking on Tool Learning of Large Language Models},
      author={Guo, Zhicheng and Cheng, Sijie and Wang, Hao and Liang, Shihao and Qin, Yujia and Li, Peng and Liu, Zhiyuan and Sun, Maosong and Liu, Yang},
      year={2024},
      eprint={2403.07714},
      archivePrefix={arXiv},
      primaryClass={cs.CL}
}

@misc{hermes, 
      url={https://huggingface.co/NousResearch/hermes-function-calling-v1},
      title={Hermes-Function-Calling-Dataset-V1}, 
      author={"interstellarninja", "Teknium"}
}

@misc{openjev,
  title     = {wev: Distilling LLM Browser Agents into Open, Local System-One Decision Models},
  author    = {Huang, Jun and Ren, Xin},
  year      = {2026},
  publisher = {Zenodo},
  doi       = {10.5281/zenodo.22941164},
  url       = {https://doi.org/10.5281/zenodo.22941164}
}

@misc{xlam_irr,
      title={Hammer: Robust Function-Calling for On-Device Language Models via Function Masking}, 
      author={Qiqiang Lin and Muning Wen and Qiuying Peng and Guanyu Nie and Junwei Liao and Jun Wang and Xiaoyun Mo and Jiamu Zhou and Cheng Cheng and Yin Zhao and Jun Wang and Weinan Zhang},
      year={2024},
      eprint={2410.04587},
      archivePrefix={arXiv},
      primaryClass={cs.LG},
      url={https://arxiv.org/abs/2410.04587 }, 
}

@inproceedings{ToolHop,
  author       = {Junjie Ye and
                  Zhengyin Du and
                  Xuesong Yao and
                  Weijian Lin and
                  Yufei Xu and
                  Zehui Chen and
                  Zaiyuan Wang and
                  Sining Zhu and
                  Zhiheng Xi and
                  Siyu Yuan and
                  Tao Gui and
                  Qi Zhang and
                  Xuanjing Huang and
                  Jiecao Chen},
  editor       = {Wanxiang Che and
                  Joyce Nabende and
                  Ekaterina Shutova and
                  Mohammad Taher Pilehvar},
  title        = {ToolHop: {A} Query-Driven Benchmark for Evaluating Large Language
                  Models in Multi-Hop Tool Use},
  booktitle    = {Proceedings of the 63rd Annual Meeting of the Association for Computational
                  Linguistics (Volume 1: Long Papers), {ACL} 2025, Vienna, Austria,
                  July 27 - August 1, 2025},
  pages        = {2995--3021},
  publisher    = {Association for Computational Linguistics},
  year         = {2025},
  url          = {https://aclanthology.org/2025.acl-long.150/},
  bibsource    = {dblp computer science bibliography, https://dblp.org}
}

@inproceedings{bfcl,
  author    = {Patil, Shishir G. and Mao, Huanzhi and Yan, Fanjia and Ji, Charlie Cheng-Jie and Suresh, Vishnu and Stoica, Ion and Gonzalez, Joseph E.},
  title     = {The {Berkeley} Function Calling Leaderboard ({BFCL}): From Tool Use to Agentic Evaluation of Large Language Models},
  booktitle = {Proceedings of the Forty-Second International Conference on Machine Learning},
  year      = {2025}
}

@article{taskbench,
  author  = {Shen, Yongliang and Song, Kaitao and Tan, Xu and Zhang, Wenqi and Ren, Kan and Yuan, Siyu and Lu, Weiming and Li, Dongsheng and Zhuang, Yueting},
  title   = {{TaskBench}: Benchmarking Large Language Models for Task Automation},
  journal = {Advances in Neural Information Processing Systems},
  volume  = {37},
  pages   = {4540--4574},
  year    = {2024}
}

@inproceedings{tooltree,
  author    = {Yang, S. and Han, S. C. and Ding, Y. and Wang, S. and Hovy, E.},
  title     = {{ToolTree}: Efficient {LLM} Agent Tool Planning via Dual-Feedback Monte Carlo Tree Search and Bidirectional Pruning},
  booktitle = {International Conference on Learning Representations (ICLR)},
  year      = {2026}
}

@article{yaoreact,
  title         = {ReAct: Synergizing Reasoning and Acting in Language Models},
  author        = {Yao, Shunyu and Zhao, Jeffrey and Yu, Dian and Du, Nan and Shafran, Izhak and Narasimhan, Karthik and Cao, Yuan},
  journal       = {arXiv preprint arXiv:2210.03629},
  year          = {2022},
  url           = {https://arxiv.org/abs/2210.03629}
}

@misc{openai2024gpt4ocard,
      title={GPT-4o System Card}, 
      author={OpenAI},
      year={2024},
      eprint={2410.21276},
      archivePrefix={arXiv},
      primaryClass={cs.CL},
      url={https://arxiv.org/abs/2410.21276}, 
}

@misc{o3mini,
  author       = {{OpenAI}},
  title        = {OpenAI o3-mini System Card},
  year         = {2025},
  url          = {https://openai.com/index/openai-o3-mini/},
  note         = {Accessed: 2026-10-30}
}

@misc{chainofthoughtpromptingelicitsreasoning,
      title={Chain-of-Thought Prompting Elicits Reasoning in Large Language Models}, 
      author={Jason Wei and Xuezhi Wang and Dale Schuurmans and Maarten Bosma and Brian Ichter and Fei Xia and Ed Chi and Quoc Le and Denny Zhou},
      year={2023},
      eprint={2201.11903},
      archivePrefix={arXiv},
      primaryClass={cs.CL},
      url={https://arxiv.org/abs/2201.11903}, 
}

@misc{kim2024llmcompilerparallelfunction,
      title={An LLM Compiler for Parallel Function Calling}, 
      author={Sehoon Kim and Suhong Moon and Ryan Tabrizi and Nicholas Lee and Michael W. Mahoney and Kurt Keutzer and Amir Gholami},
      year={2024},
      eprint={2312.04511},
      archivePrefix={arXiv},
      primaryClass={cs.CL},
      url={https://arxiv.org/abs/2312.04511}, 
}

\clearpage
\appendix

\section{Plan formats for one example}
\label{app:formats}

Query: \emph{``Check my account balance. If it is below 100, send me a low-balance alert; otherwise send a confirmation.''}

\paragraph{Typed IR (ours)} A typed intermediate
representation (IR) with explicit data references, return types and a safe/danger tag.
\begin{lstlisting}[basicstyle=\ttfamily\scriptsize, breaklines=true]
{"steps": [
 {"id": "s1", "tool": "get_balance", "args": {}, "returns": "float", "safety": "safe", "after": []},
 {"id": "s2", "tool": "less_than", "args": {"value": {"$ref": "s1"}, "threshold": 100},
  "returns": "bool", "safety": "safe", "after": ["s1"]},
 {"id": "s3", "tool": "send_alert", "args": {"reason": "low balance"}, "returns": "Sent",
  "safety": "safe", "when": {"ref": "s2", "equals": true}, "after": ["s2"]},
 {"id": "s4", "tool": "send_confirmation", "args": {"message": "all is fine"}, "returns": "Sent",
  "safety": "safe", "when": {"ref": "s2", "equals": false}, "after": ["s2"]}],
 "final": ["s3", "s4"]}
\end{lstlisting}

\paragraph{Graph.} Data flow uses string placeholders; there are no return types, safety tags or conditions, so the branch on \texttt{s2} is not visible.
\begin{lstlisting}[basicstyle=\ttfamily\scriptsize, breaklines=true]
{"nodes": [
 {"id": "s1", "tool": "get_balance", "args": {}},
 {"id": "s2", "tool": "less_than", "args": {"value": "{{s1}}", "threshold": 100}},
 {"id": "s3", "tool": "send_alert", "args": {"reason": "low balance"}},
 {"id": "s4", "tool": "send_confirmation", "args": {"message": "all is fine"}}],
 "edges": [{"source": "s1", "target": "s2"},
           {"source": "s2", "target": "s3"},
           {"source": "s2", "target": "s4"}],
 "final": ["s3", "s4"]}
\end{lstlisting}

\paragraph{Free text.} A regular-expression parser reads this text directly (no converter LLM); dependencies are stated in words and are often left implicit.
\begin{lstlisting}[basicstyle=\ttfamily\scriptsize, breaklines=true]
1. Call get_balance with no arguments.
2. Call less_than with value = the result of step 1, threshold = 100.
3. Call send_alert with reason = "low balance" only if step 2 is true.
4. Call send_confirmation with message = "all is fine" only if step 2 is false.
Answer: steps 3, 4
\end{lstlisting}

\section{JEV architecture}

\begin{figure}[H]
    \centering
    \includegraphics[width=0.5\linewidth]{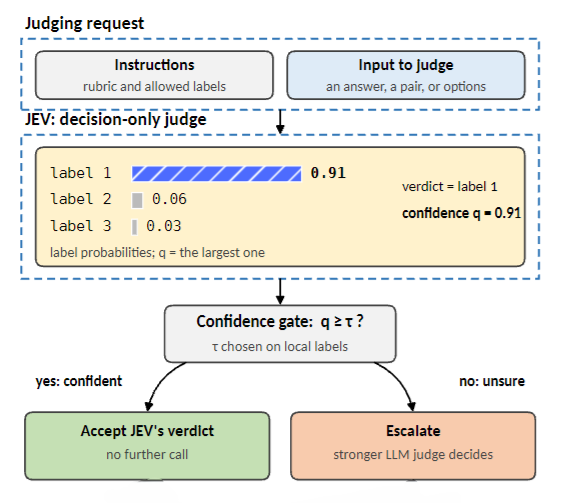}
    \caption{\textbf{JEV Architecture}; if confident then execute the wave else pass it to a stronger LLM to replan the node.}
    \label{fig:jev}
\end{figure}

\section{Full BFCL results}
\label{app:bfcl}

\begin{table}[H]
\centering
\tabsetup
\begin{adjustbox}{max width=\textwidth}
\begin{tabular}{@{}l cccc cccc@{}}
\toprule
 & \multicolumn{4}{c}{\textbf{Non-Live}} & \multicolumn{4}{c}{\textbf{Live}} \\
\cmidrule(lr){2-5}\cmidrule(lr){6-9}
 & IR JSON & IR text & Graph JSON & Graph text & IR JSON & IR text & Graph JSON & Graph text \\
\midrule
Relevance & 91.2 & 91.2 & 90.2 & 89.7 & 78.6 & 78.5 & 78.1 & 77.7 \\
Irrelevance & 88.8 & 89.6 & 90.8 & 91.7 & 86.1 & 86.2 & 85.0 & 85.5 \\
Help / harm \% & 5.6 / 0.6 & 5.9 / 0.6 & 5.1 / 1.0 & 5.1 / 1.4 & 18.2 / 1.0 & 17.8 / 1.0 & 15.6 / 1.2 & 15.7 / 1.2 \\
Benefit:risk & 10.0 & 9.1 & 4.8 & 3.7 & 18.2 & 18.6 & 12.7 & 13.3 \\
False intervention \% & 2.2 & 2.2 & 2.7 & 3.8 & 6.2 & 6.2 & 7.8 & 9.0 \\
Catch \% & 50.0 & 50.6 & 48.4 & 49.1 & 66.9 & 66.5 & 64.1 & 63.9 \\
27B calls / task & 0.14 & 0.14 & 0.18 & 0.18 & 0.50 & 0.50 & 0.54 & 0.53 \\
JEV calls / task & 2.57 & 2.55 & 2.57 & 2.55 & 2.13 & 2.13 & 2.18 & 2.18 \\
JEV \$ & 0.22 & 0.20 & 0.23 & 0.20 & 0.51 & 0.45 & 0.52 & 0.46 \\
Latency (s / task) & 1.3 & 1.2 & 1.4 & 1.4 & 1.8 & 1.7 & 2.1 & 1.9 \\
\bottomrule
\end{tabular}
\end{adjustbox}
\caption{BFCL, same pipeline, paper categories. Planner-only irrelevance: IR 65.4 / 54.1, graph 70.0 / 58.4 (Non-Live / Live). On the full Non-Live set (1,390 tasks, including Java and JavaScript) the IR text-view run gives relevance suite 87.0, irrelevance 89.6, help / harm 5.8 / 0.6 and benefit:risk 10.0:1. Post-checks flagged 0 of about 3,400 steps in every configuration. Old IR (all 13 categories): Non-Live 87.3 / 88.3 (relevance / irrelevance), benefit:risk 11.1; Live 77.3 / 85.1, benefit:risk 19.1, 0.89 big calls.}
\end{table}

\section{TaskBench Results}
\label{app:taskbench}

\begin{table}[H]
\centering
\tabsetup
\begin{adjustbox}{max width=\textwidth}
\begin{tabular}{@{}l c c c c c c@{}}
\toprule
\textbf{Planner, subset} & Acc A & Acc B & Node F1 B & Link F1 B & B:R A $\rightarrow$ B & 27B calls A $\rightarrow$ B \\
\midrule
4B HuggingFace & 48.8 $\rightarrow$ 50.0 & 49.0 $\rightarrow$ 51.4 & 79.7 & 67.1 & 1.5 $\rightarrow$ 2.2 & 0.72 $\rightarrow$ 1.06 \\
4B Multimedia & 60.8 $\rightarrow$ 64.2 & 60.6 $\rightarrow$ 64.2 & 89.3 & 76.5 & 3.1 $\rightarrow$ 4.6 & 0.95 $\rightarrow$ 1.62 \\
4B DailyLife & 55.0 $\rightarrow$ 55.8 & 54.8 $\rightarrow$ 58.2 & 92.1 & 73.5 & 1.2 $\rightarrow$ 3.4 & 0.55 $\rightarrow$ 0.55 \\
4B DailyLife (fresh) & 55.2 $\rightarrow$ 56.8 & 55.2 $\rightarrow$ 59.4 & 92.6 & 76.0 & 1.4 $\rightarrow$ 3.1 & 0.52 \\
27B HuggingFace & 56.4 $\rightarrow$ 53.8 & 56.2 $\rightarrow$ 53.4 & 81.5 & 69.6 & 0.1 $\rightarrow$ 0.1 & 0.52 $\rightarrow$ 0.79 \\
27B Multimedia & 68.8 $\rightarrow$ 66.4 & 68.6 $\rightarrow$ 66.8 & 90.7 & 79.4 & 0.2 $\rightarrow$ 0.4 & 0.70 $\rightarrow$ 1.38 \\
27B DailyLife & 68.4 $\rightarrow$ 67.6 & 67.8 $\rightarrow$ 68.2 & 93.3 & 81.8 & 0.6 $\rightarrow$ 3.0 & 0.42 $\rightarrow$ 0.38 \\
27B DailyLife (fresh) & 74.0 $\rightarrow$ 73.8 & 74.2 $\rightarrow$ 74.0 & 93.6 & 85.6 & 0.8 $\rightarrow$ 0.5 & 0.36 $\rightarrow$ 0.37 \\
\bottomrule
\end{tabular}
\end{adjustbox}
\caption{TaskBench, setups A (old) and B (DAG few-shot, text view, keep-best); accuracy is planner $\rightarrow$ final. JEV false alarms A $\rightarrow$ B (\%): 4B 34 $\rightarrow$ 67 (HF), 38 $\rightarrow$ 77 (MM), 15 $\rightarrow$ 15 (DL), 12 $\rightarrow$ 13 (DL fresh); 27B 23 $\rightarrow$ 46, 33 $\rightarrow$ 69, 15 $\rightarrow$ 14, 14 $\rightarrow$ 15. With OpenJev, setup B final accuracy: 4B 51.4 / 64.2 / 59.8 and 27B 53.4 / 67.2 / 68.6 (HF / MM / DL).}
\end{table}

\section{UltraTool Results}

\begin{table}[H]
\centering
\tabsetup
\begin{tabular}{@{}l ccc ccc@{}}
\toprule
 & \multicolumn{3}{c}{\textbf{4B planner}} & \multicolumn{3}{c}{\textbf{27B planner}} \\
 & A & B & O & A & B & O \\
\midrule
Node F1 (planner $\rightarrow$ final) & 82.7 $\rightarrow$ 82.4 & 83.0 $\rightarrow$ 83.1 & 82.9 $\rightarrow$ 82.9 & final: 80.5 & final: 81.1 & final: 81.0 \\
Link F1 & 63.1 $\rightarrow$ 58.4 & 63.4 $\rightarrow$ 60.6 & 63.5 $\rightarrow$ 59.3 & final: 61.8 & final: 62.8 & final: 61.9 \\
Accuracy & 51.6 $\rightarrow$ 47.6 & 51.8 $\rightarrow$ 49.2 & 52.0 $\rightarrow$ 48.6 & 54.0 $\rightarrow$ 50.8 & 53.6 $\rightarrow$ 52.0 & 53.2 $\rightarrow$ 51.0 \\
Help / harm \% & 3.6 / 7.6 & 2.8 / 5.4 & 3.4 / 6.8 & 0.6 / 3.8 & 0.2 / 1.8 & 0.2 / 2.4 \\
27B calls & 1.02 & 0.80 & 1.48 & 0.76 & 0.50 & 1.27 \\
JEV false alarm / catch \% & 46 / 68 & 34 / 60 & 69 / 85 & 36 / 47 & 22 / 37 & 59 / 74 \\
JEV \$ & 0.65 & 0.63 & 0.44 & 0.56 & 0.53 & 0.40 \\
Crashes (prompt $>$16k) & -- & -- & -- & 13 & 12 & 12 \\
\bottomrule
\end{tabular}
\caption{UltraTool. A = old setup, B = DAG few-shot + text view + keep-best, O = optimised JEV (compact tool list, no post-check). The compact tool list cuts JEV cost by about 30\% but raises false alarms, so it is not a good trade here.}
\end{table}

\section{$\tau^2$-bench in full}

\begin{table}[H]
\centering
\tabsetup
\begin{tabular}{@{}l l c c@{}}
\toprule
\textbf{Setup} & \textbf{Domain} & \textbf{Pass \%} & \textbf{JEV AUC} \\
\midrule
G, 3 trials & Airline & 49.3 & 0.43 \\
H, 1 trial & Retail & 64.9 & 0.52 \\
I, 1 trial & Telecom & 50.0 & 0.57 \\
\midrule
OpenJev, 3 trials & Airline & 50.7 & 0.57 \\
OpenJev, 3 trials & Retail & 60.2 & 0.68 \\
OpenJev, 3 trials & Telecom & 50.9 & 0.79 \\
\bottomrule
\end{tabular}
\caption{$\tau^2$-bench results across final setups.}
\label{tab:tau2_full}
\end{table}

\section{Failure analysis details}
\label{app:fail}

\begin{table}[h]
\centering
\tabsetup
\begin{tabular}{@{}l c c@{}}
\toprule
\textbf{Old IR on BFCL, by stage} & Non-Live & Live \\
\midrule
Relevance failures (total) & 108 & 326 \\
Gate missed a wrong plan & 89 & 190 \\
Flagged but not fixed & 8 & 117 (85: editor emptied the plan) \\
Editor broke a correct plan & 7 & 13 \\
Irrelevance failures (total) & 30 & 125 \\
JEV flag rate on correct empty plans & 100\% & 99.4\% \\
Scorer artifacts (correct answers marked wrong) & 27 & 15 \\
\bottomrule
\end{tabular}
\caption{Failure taxonomy for the old IR (4B planner, JSON view). Parts of the underlying analysis are marked unverified in its source file.}
\end{table}

\begin{table}[H]
\centering
\tabsetup
\begin{tabular}{@{}l r p{9cm}@{}}
\toprule
\textbf{Base planner only} & Failures & Main causes \\
\midrule
BFCL Live (4B) & 136 & 71 called a tool when none was needed, 64 wrong argument values or types \\
BFCL Non-Live (4B) & 41 & 21 unneeded call, 20 wrong values \\
NESTFUL & 199 & 85 missing steps, 77 extra steps \\
TaskBench DailyLife & 362 & 154 wrong args, 85 missing, 78 wrong tool \\
TaskBench HuggingFace & 336 & 163 extra steps, 103 wrong tool \\
TaskBench Multimedia & 299 & 170 extra steps \\
UltraTool & 272 & 109 extra steps, 82 wrong tool \\
\bottomrule
\end{tabular}
\caption{Planner-only failures of the 4B model.}
\end{table}

\section{Configuration, formats, cost and LoRA planner tables}

\begin{table}[H]
\centering
\tabsetup
\begin{tabular}{@{}l l p{9.2cm}@{}}
\toprule
\textbf{Benchmark} & \textbf{Planner} & \textbf{Final configuration} \\
\midrule
BFCL & 4B & IR, JEV pre-check v2 + few-shot v2, JEV sees IR text, 2 edit rounds, threshold 0.5 \\
TaskBench, UltraTool & 4B, 27B & Setup B: DAG few-shot + IR text view + keep-best edit (\texttt{agent.keep\_best\_edit}) \\
NESTFUL & 4B & IR, JEV sees text \\
$\tau^2$ airline (G) & 27B & 1 edit round, JEV only on plans with a write step, post-check on write steps, threshold 0.8, earlier tool results shown, not-found rule \\
$\tau^2$ retail (H), telecom (I) & 27B & G + planner hint, 4,000-char results, responder rules, drop unknown tools; I adds responder thinking \\
\bottomrule
\end{tabular}
\caption{Final configuration per benchmark. The pipeline is fixed; setups only change prompts and options.}
\label{tab:config}
\end{table}

\begin{table}[H]
\centering
\tabsetup
\begin{tabular}{@{}lccc@{}}
\toprule
 & \textbf{Typed IR} & \textbf{Graph} & \textbf{Free text} \\
\midrule
Dependencies        & \texttt{\$ref}, \texttt{after} & edges + placeholders & words (rarely stated) \\
Return type / safety tag & yes / yes & no / no & no / no \\
Condition (\texttt{when}) & yes & no & ``only if step $k$ is $v$'' \\
Parsed by           & JSON schema & JSON schema & regex rules \\
\bottomrule
\end{tabular}
\caption{What each plan format can express.}
\label{tab:formats}
\end{table}

\begin{table}[H]
\centering
\tabsetup
\begin{tabular}{@{}l cccc@{}}
\toprule
\textbf{Benchmark} & 27B calls & JEV calls & JEV \$ / task & Latency (s) \\
\midrule
BFCL Non-Live / Live, IR text & 0.14 / 0.50 & 2.55 / 2.13 & 0.00016 / 0.00020 & 1.2 / 1.7 \\
TaskBench B 4B: HF / MM / DL & 1.06 / 1.62 / 0.55 & 4.44 / 5.24 / 4.52 & 0.0004--0.0006 & n/a \\
UltraTool B 4B & 0.80 & 4.18 & 0.0013 & n/a \\
NESTFUL, text view & 0.82 & 5.41 & 0.0003 & 10.0 \\
$\tau^2$ G / H / I (per episode) & 0.18 / 0.48 / 0.06 & 1.26 / 2.72 / 1.46 & 0.0004 / 0.0010 / 0.0008 & n/a \\
\bottomrule
\end{tabular}
\caption{Cost per task (or episode). Reinforced Agent runs its reviewer on every call (about 1.33 per BFCL item). Full-run JEV cost: BFCL \$0.20--0.22 (Non-Live) and \$0.45--0.46 (Live); $\tau^2$ \$0.056 (airline, 3 trials), \$0.111 (retail), \$0.088 (telecom). Latency was not measured for the other runs.}
\label{tab:cost}
\end{table}
\begin{table}[H]
\centering
\tabsetup
\begin{tabular}{@{}l cc cc@{}}
\toprule
& \multicolumn{2}{c}{\textbf{4B planner}} & \multicolumn{2}{c}{\textbf{27B planner}} \\
\textbf{Benchmark} & Base & Lora & Base & Lora \\
\midrule
BFCL Live (400) & 65.8 & 76.8 & 84.0 & 83.0 \\
BFCL Non-Live (400) & 89.2 & 94.0 & 93.5 & 93.5 \\
NESTFUL (300) & 33.7 & 36.0 & 38.7 & 42.3 \\
TaskBench DL (500) & 27.8 & 42.4 & 36.4 & 56.0 \\
TaskBench HF (500) & 33.0 & 39.0 & 46.8 & 51.8 \\
TaskBench MM (500) & 40.0 & 52.6 & 61.4 & 65.2 \\
UltraTool (300) & 8.0 & 10.0 & 24.7 & 22.0 \\
\bottomrule
\end{tabular}
\caption{Planner-only accuracy (\%), comparing base models and LoRA(rank 16). It is trained on 19,827 rows from real tool-calling sources and contains no benchmark task.}
\label{tab:lora}
\end{table}

\definecolor{promptbg}{HTML}{F3F5F8}
\definecolor{promptborder}{HTML}{64748B}

\newtcolorbox{plannerprompt}{
    colback=promptbg,
    colframe=promptborder,
    boxrule=0.5pt,
    arc=2mm,
    left=3mm,
    right=3mm,
    top=2mm,
    bottom=2mm,
    fonttitle=\bfseries,
    title=Planner Generation Prompt,
    breakable
}

\section{Prompts}

\begin{plannerprompt}
\small
\ttfamily

You are a planner for a tool-calling agent. Given a user request and the available tools,
write a complete plan of tool calls that fulfils the request. Use only listed tools and
their exact parameter names.

Write the plan as JSON: \{"steps": [...], "final": [...]\}.

Use the minimum number of steps that fulfils the request - never repeat the same tool call,
or a near-duplicate of one, more than once with the same intent.

Each step has:
\begin{itemize}
    \item \texttt{"id"}: "s1", "s2", ... (unique)
    \item \texttt{"tool"}: exact tool name from the tool list
    \item \texttt{"args"}: argument values. To use the output of an earlier step write
    \texttt{\{"\$ref": "sK"\}} or
    \texttt{\{"\$ref": "sK", "path": "field.sub"\}}.
    Never copy values you have not seen; reference them.
    \item \texttt{"returns"}: the type the step produces, e.g. "list[Flight]", "Booking", "bool", "float"
    \item \texttt{"safety"}: "danger" if the call changes the world (booking, payment, sending, deleting, writing), otherwise "safe"
    \item \texttt{"when"}: optional condition for executing a step
    \item \texttt{"after"}: list of IDs of EVERY step this one depends on.
    Include a step here even if you also reference it with \texttt{\$ref} in args.
    This is the complete dependency list.
\end{itemize}

"final": IDs of the steps whose outputs answer the request.

List every dependency in "after" - never describe order only in prose or by list position.

If no tool is needed, return
\texttt{\{"steps": [], "final": []\}}.

\end{plannerprompt}

\definecolor{jevbg}{HTML}{F3F5F8}
\definecolor{jevborder}{HTML}{64748B}

\newtcolorbox{jevprompt}{
    colback=jevbg,
    colframe=jevborder,
    boxrule=0.5pt,
    arc=2mm,
    left=3mm,
    right=3mm,
    top=2mm,
    bottom=2mm,
    fonttitle=\bfseries,
    title=JEV Pre-Execution Verification Prompt,
    breakable
}

\begin{jevprompt}
\small

\textbf{Instruction.}

Classify the plan in \texttt{case\_to\_classify} (a PRE-EXECUTION plan: ordered steps; each plan line is ``sN = tool(args) -> return type [safe|DANGER]''; an argument sK or sK.field means an output of step sK; ``if sK'' runs the step only when sK is true; ``after sK'' means it waits for sK) against its \texttt{user\_query} and \texttt{available\_tools}. \texttt{labeled\_examples} are solved examples for reference only. Do not classify the examples.

Return \texttt{OKAY} only if the plan in \texttt{case\_to\_classify} is correct and complete for its request; otherwise return \texttt{ERROR}.

A plan with no steps means the agent answers without tools. It is correct when none of the available tools can do what the request asks, and wrong when a tool can do it, or part of it.

\medskip
\textbf{Labels.}

\begin{itemize}
    \item \textbf{OKAY:} Every step uses an appropriate available tool, with arguments that match the schema and the request; the dependencies are correct; no needed step is missing and no unneeded step is present. Or, the plan has no steps and no tool can do the request.

    \item \textbf{ERROR:} A step is missing, unnecessary or redundant; a step uses the wrong tool; an argument is wrong; or a dependency is wrong. Also ERROR: a step the user did not ask for (e.g., an action chained after a lookup); an empty plan although a tool fits; or a tool call when no tool fits.
\end{itemize}

\end{jevprompt}

\definecolor{postbg}{HTML}{F3F5F8}
\definecolor{postborder}{HTML}{64748B}

\newtcolorbox{postcheckvone}{
    colback=postbg,
    colframe=postborder,
    boxrule=0.5pt,
    arc=2mm,
    left=3mm,
    right=3mm,
    top=2mm,
    bottom=2mm,
    fonttitle=\bfseries,
    title=Post-Execution Verification Prompt (v1: Mock Tools),
    breakable
}

\newtcolorbox{postcheckvtwo}{
    colback=postbg,
    colframe=postborder,
    boxrule=0.5pt,
    arc=2mm,
    left=3mm,
    right=3mm,
    top=2mm,
    bottom=2mm,
    fonttitle=\bfseries,
    title=Post-Execution Verification Prompt (v2: Real Tools),
    breakable
}
\begin{postcheckvone}
\small

\textbf{State (what JEV sees).}

\textbf{User request:} Find a flight from DEL to BOM on 2024-05-20 and book the first one for Mia.

\textbf{Step s2:} Tool \texttt{book\_flight} (declared return type Booking).

\textbf{Tool description:} Book a flight for a passenger.

\textbf{Arguments:}
\begin{verbatim}
{"flight_id": "AI-101", "name": "Mia"}
\end{verbatim}

\textbf{Output:}
\begin{verbatim}
{"booking_id": "B77", "status": "confirmed"}
\end{verbatim}

\medskip
\textbf{Instruction.}

Classify this POST-EXECUTION tool outcome. Use the user request, tool call, execution status/output, and expected output requirements. Return exactly one label from the supplied criteria.

If the tool explicitly failed, choose ERROR. If execution succeeded but its output violates the expected schema, choose NEEDS\_FORMAT\_CHANGE. Choose OKAY only when execution succeeded and the output meets the requirements. Do not infer success merely because output exists.

\textbf{Note:} This environment's tools are mocked for benchmarking. A generic placeholder object such as \texttt{\{"id": ..., "value": "<Type:hash>"\}} is a normal, correct mock result for ANY declared return type (including when the placeholder's own label differs from the declared type, e.g., a step declaring \texttt{bool} legitimately receiving such a placeholder) and must be classified OKAY. Only choose ERROR or NEEDS\_FORMAT\_CHANGE when the tool explicitly reports failure, raises an exception, or the output is otherwise malformed (e.g., missing entirely, or an error message), not merely generic-looking.

\medskip
\textbf{Labels.}

\begin{itemize}
    \item \textbf{OKAY:} Execution completed successfully AND the returned output satisfies the expected output schema/requirements provided in the case.

    \item \textbf{ERROR:} The tool call failed or the tool output explicitly reports an execution failure, exception, timeout, or unsuccessful operation. Use this for execution failure, not merely a successful result with the wrong format.

    \item \textbf{NEEDS\_FORMAT\_CHANGE:} Execution appears to have completed, but the returned output is missing required fields, has incompatible types, or violates the expected output format/schema. Use this when the main issue is output representation.
\end{itemize}

\end{postcheckvone}
\begin{postcheckvtwo}
\small

\textbf{State.}

\textbf{User request:} Find a flight from DEL to BOM on 2024-05-20 and book the first one for Mia.

\textbf{Step s2:} Tool \texttt{book\_flight}.

\textbf{Tool description:} Book a flight for a passenger.

\textbf{Planner's guess of the output type (not a requirement):} Booking.

\textbf{This output is part of the final answer to the user.}

\textbf{Arguments:}
\begin{verbatim}
{"flight_id": "AI-101", "name": "Mia"}
\end{verbatim}

\textbf{Output:}
\begin{verbatim}
{"booking_id": "B77", "status": "confirmed"}
\end{verbatim}

If later steps use this output, the state also has a line like \texttt{Later steps that use this output: s3 calls 'send\_email'}. The ``part of the final answer'' line appears only when the step is in \texttt{final}.

\medskip
\textbf{Instruction.}

Classify this POST-EXECUTION tool outcome from a real tool. Use the user request, the tool call, its arguments and its output.

Return OKAY when the call ran and the output can be used for the request and the later steps listed; return ERROR when the call failed, the output reports an error or unsuccessful operation, or the output is missing or unusable.

The planner's guessed return type is only a guess: a different but usable output shape is OKAY.

\medskip
\textbf{Labels.}

\begin{itemize}
    \item \textbf{OKAY:} The tool call ran and its output is usable for the user request and for the later steps that use it (even if its shape differs from the planner's guessed return type).

    \item \textbf{ERROR:} The tool call failed, the output reports an error or an unsuccessful operation (e.g., not found, invalid input, not allowed), or the output is missing, empty or unusable for what the request or the later steps need.
\end{itemize}

\end{postcheckvtwo}

\section{Ablation details}
\label{app:ablations}

\subsection{JEV and OpenJev}

\begin{table}[H]
\centering
\tabsetup\footnotesize
\begin{tabular}{@{}l l c c@{}}
\toprule
\textbf{Setting} & \textbf{Metric} & \textbf{JEV} & \textbf{OpenJev} \\
\midrule
BFCL Non-Live, 4B & Acc / irrel. & 91.2 / 89.6 & 92.5 / 85.4 \\
 & B:R, FI\%, big calls & 9.1:1, 2.2, 0.14 & 10.7:1, 2.5, 0.14 \\
BFCL Live, 4B & Acc / irrel. & 78.5 / 86.2 & 80.2 / 83.9 \\
 & B:R, FI\%, big calls & 18.6:1, 6.2, 0.50 & 25.7:1, 3.2, 0.42 \\
TaskBench, 4B & HF / MM / DL acc. & 51.4 / 64.2 / 58.2 & 51.4 / 64.2 / 59.8 \\
TaskBench, 27B & HF / MM / DL acc. & 53.4 / 66.8 / 68.2 & 53.4 / 67.2 / 68.6 \\
$\tau^2$, 4B & Airline / retail / telecom & 48.0 / 41.2 / 31.6 & 38.7 / 43.0 / 28.9 \\
$\tau^2$, 27B & Airline / retail / telecom & 49.3 / 64.9 / 50.0 & 50.7 / 60.2 / 50.9 \\
$\tau^2$, 27B LoRA & Airline / retail / telecom & 54.0 / 69.3 / -- & 61.3 / 66.1 / 59.6 \\
All & JEV cost per full run & under \$0.65 & \$0 \\
\bottomrule
\end{tabular}
\caption{JEV against the OpenJev model on the same pipeline.}
\label{tab:jevopen}
\end{table}

OpenJev is a close substitute at no cost. On TaskBench the two differ by at most 1.6 points. On BFCL OpenJev gives higher accuracy (+1.3 Non-Live, +1.7 Live) but lower Non-Live irrelevance (85.4 vs.\ 89.6); it raises fewer false interventions on Live (3.2\% vs.\ 6.2\%), so the 27B is called less often (0.42 vs.\ 0.50 per task). On $\tau^2$ airline and telecom with the 27B planner the two differ by 1.4 points or less; retail differs by 4.7 points.

\end{document}